\documentclass[10pt,twocolumn,letterpaper]{article}
\usepackage[T1]{fontenc}
\usepackage{times}
\usepackage{helvet}
\usepackage{courier}
\usepackage[letterpaper,left=0.75in,right=0.75in,top=0.75in,bottom=1in,columnsep=0.33in]{geometry}
\usepackage[hyphens]{url}
\usepackage{graphicx}
\usepackage[authoryear,round]{natbib}
\setcitestyle{aysep={}}
\usepackage{booktabs}
\usepackage[font=small,labelfont=bf]{caption}
\usepackage[small,compact]{titlesec}
\usepackage[hidelinks]{hyperref}
\hypersetup{pdftitle={LLM-Compiled Wiki vs. Vector RAG for Classroom Question Answering},pdfauthor={Brian Wright}}

\title{\Large\bfseries LLM-Compiled Wiki vs.\ Vector RAG for Classroom Question Answering}
\author{Brian Wright\\
School of Data Science, University of Virginia\\
\texttt{brianwright@virginia.edu}}
\date{}

\begin{document}

\maketitle

\begin{abstract}
Large language models are increasingly deployed as course-specific tutors to enhance student learning, but their usefulness depends on being grounded in vetted instructional materials that are often updated during the semester. Our prior work built a multimodal retrieval-augmented generation (RAG) system over an authentic machine learning course corpus (DS3001 Foundations of Machine Learning) and found that retrieval improved contextual grounding, but that fixed retrieval strategies were suboptimal as performance depended sharply on question specificity and on how text and image context were composed. That result motivates a different question: whether how a corpus is structured at ingest time matters more than how much is retrieved at query time. We present a controlled comparison of two knowledge representations over the same classroom corpus, the full DS3001 course and its companion online text (81 documents, about 235k tokens). The first is (A) vector RAG, replicating the best-performing configuration from our prior study. The second is (B) an LLM-compiled wiki, following Karpathy's proposal \citep{karpathy2026llmwiki}, in which the corpus is synthesized at ingest into linked concept pages that cite their source materials and that the model navigates at question time. Five conditions separate the effect of representation from the effect of context volume: generation with closed book (no access to course materials), bounded RAG retrieval (top-k), RAG  corpus in full context, bounded wiki navigation (top-docs), and the full wiki in context. Wiki navigation and RAG retrieval are also evaluated on token budget cost thresholds. We evaluate 100 questions (single-topic, cross-topic, and unanswerable controls), scored by an LLM judge for correctness, context recall (gold in ctx) and groundedness in the course material. Under the matched token budget the two representations trade places. Wiki navigation is more accurate on questions that link several course topics (9.96 vs.\ 9.49 out of 10, 95\% CI on the difference [0.24, 0.73]), because it more often brings every needed source into context. RAG retrieval is slightly ahead on single-topic questions (9.93 vs.\ 9.73), where the wiki's summaries sometimes omit a detail the raw files contain. Halving the token budget widens the wiki's groundedness advantage on cross-topic questions (93\% vs.\ 73\% grounded). Wiki navigation matched the whole-wiki condition while only reading about 14\% of the wiki. With everything in context, the two representations were indistinguishable, though the costs were widely different with RAG retrieval using almost 4 times the number of tokens. Every grounded condition beat the closed-book model, 58\% of whose answers made claims the course material does not support. For instructors, the results favor a compiled, navigable wiki to allow robust answers that connect across course topics.
\end{abstract}

\section{Introduction}

\subsection{Motivation}

Large language models are rapidly being adopted as course-specific tutoring tools. Left ungrounded, however, a general-purpose LLM answers from parametric knowledge that may conflict with how a particular course defines, sequences, or scopes its content; effective educational deployment therefore requires grounding responses in vetted course materials so that answers align with the local curriculum and instructional level \citep{li2025retrieval,jain2025aligning}.

Retrieval-augmented generation (RAG) is the standard mechanism for such grounding \citep{lewis2020retrieval}. In our prior work, we built a multimodal RAG system over authentic materials from a machine learning course (DS3001) including lecture slides, lecture audio transcripts, and course readings and found that retrieval substantially improved contextual grounding \citep{wright2026multimodal}. But the same study surfaced a more troubling result: \emph{fixed retrieval strategies are suboptimal}. Performance depended sharply on question specificity and on how the context window was composed. Swapping retrieved text for top-ranked images achieved perfect context recall on specific questions under a five-text, five-image configuration, yet the same strategy degraded faithfulness and factual correctness on generic questions. No single retrieval configuration served all question types well.

This finding reframes the design problem.  RAG makes its structural commitments at query time retrieving isolated, similarity-ranked chunks and asks the generator to assemble them into a coherent answer. An alternative is to make those commitments at \emph{ingest} time, compiling the corpus into a structured, linked wiki of concept pages, with explicit cross-references and citations back to the raw source materials, which the model then navigates when answering. This ``LLM-compiled wiki'' \citep{karpathy2026llmwiki} approach trades query-time chunk retrieval for curated synthesis, explicit concept links, and built-in provenance. If how context is structured and selected matters more than how much is retrieved, then the representation itself, not the retrieval policy, may be the more consequential design choice.

\subsection{Effective Teaching Practices with Chatbots}

Grounding a chatbot in course materials is necessary but not sufficient for it to teach well. A growing body of classroom-deployment research argues that how a tutor is designed to interact matters as much as what it can retrieve. Scaffolded, Socratic designs that pose guiding questions rather than resolving a problem outright have been shown, in a deployed undergraduate CS tutoring system, to shift students from vague help-seeking toward more deliberate, strategic use of the tool \citep{sunil2025socraticai}; teacher presence in how a chatbot-based activity is designed similarly shapes how much students engage with it \citep{li2025teacher}. These effects, however, do not transfer cleanly from controlled studies to real classrooms. An analysis of thousands of real student-tutor conversations found a persistent mismatch between the scaffolding behavior benchmarks assume and how students actually steer real interactions toward their own goals \citep{neagu2026rethinking}. This provides support for evaluating on authentic classroom questions over authentic course material, as we do here, rather than on synthetic benchmark sets. Generative AI should be taught and used in ways that promote discernment and critical thinking rather than substituting for them \citep{wall2025generative}, and a broader review of classroom deployments finds outcomes depend heavily on how the tool is embedded in instruction rather than on model capability alone \citep{wang2025generative}. Recent field studies of instructors building course-specific AI tutors at institutional scale report that turning these commitments into practice is difficult, and that instructors' biggest challenges center on getting a tutor to reflect a course's own structure and sequencing rather than just answering questions correctly in isolation \citep{ko2026toward}.

That last challenge is where knowledge representation stops being a retrieval-engineering detail and becomes a pedagogical one. A tutor that scaffolds understanding, cites its sources, and helps a student see how today's material builds on an earlier lecture needs access to a course's connective structure. This includes its definitions, its sequencing, and organic cross-references not just to the passage nearest a query. This is exactly the structure an LLM-compiled wiki makes explicit at ingest time, while vector RAG reconstructs it, if at all, only implicitly through whatever happens to be retrieved. The comparison in this paper is designed to test whether that difference in representation actually shows up on questions that require connecting ideas across a semester's worth of material.

Head-to-head comparisons of compiled wikis against  RAG are beginning to appear: \citet{cochran2026vector} preregistered such a comparison on a small multi-domain research corpus, finding that vector RAG won on single-fact lookup while the wiki won on cross-paper synthesis, with no architecture dominating every endpoint. But no such comparison exists in an educational setting with authentic classroom data, where the question distribution is pedagogically shaped and alignment with vetted materials matters as much as raw correctness \citep{jain2025aligning}. Meanwhile, the graph- and structure-augmented retrieval literature suggests that structure helps multi-hop and relational questions but can hurt simple fact lookup \citep{peng2024graph,zhou2025indepth,aboulela2025exploring}, a trade-off that remains untested on course corpora.

\subsection{Research Questions}

We ask three questions. \textbf{RQ1:} Does an LLM-compiled wiki improve response quality over vector RAG on classroom question answering, holding the generator LLM, corpus, and question set constant? \textbf{RQ2:} How do gains vary by question type: single-fact lookup vs.\ multi-hop concept linking? \textbf{RQ3:} What are the trade-offs as it relates to budget constraints as measured by token allocation?

\section{Background}

\subsection{Learning Outcomes from AI Chatbots}

The case for classroom chatbots ultimately rests on whether they improve learning, not just whether they answer accurately. The experimental evidence here is larger and more consistent than the accuracy literature alone: a meta-analysis of 24 randomized studies found AI chatbots produced a large effect on students' learning outcomes, with stronger effects in higher education than in K--12 settings and, notably, stronger effects for shorter interventions than sustained ones \citep{wu2024chatbots}. A more recent meta-analysis specific to ChatGPT, pooling 35 experimental studies, found a moderate-to-large effect on both cognitive and non-cognitive outcomes, with the instructional mode a chatbot is embedded in among the significant moderators \citep{wu2026chatgpt}. A randomized controlled trial in an authentic physics classroom found AI-tutored students outperformed those in active-learning in-class sessions on the same material \citep{kestin2025tutoring}. Retrieval-augmented chatbots specifically, not just chatbots in general, show this pattern as well. A RAG-grounded course chatbot deployed in a materials science course was found to measurably enhance students' learning, not merely their perception of it \citep{thway2025harnessing}.

Two things follow from this literature for the present study. First, the moderators of chatbot effectiveness are consistently about \emph{design}. These include the instructional mode, intervention structure, and how the tool is embedded rather than raw model capability. This reinforces the teaching-practices argument that knowledge representation is one such design choice, and its effect on outcomes is testable rather than assumed. Second, grounding a chatbot in course material is not an end in itself; it is a means to protect the learning-outcome gains this literature documents, since an ungrounded or fabricating chatbot risks reproducing the curriculum misalignment that motivated our prior RAG work in the first place \citep{wright2026multimodal}. 

\subsection{Retrieval-Augmented Generation}

RAG conditions a generator on documents retrieved from an external corpus, originally formulated for knowledge-intensive NLP tasks \citep{lewis2020retrieval}. It is now widely framed as a practical reliability layer that grounded outputs in external evidence reduces hallucinations and enables knowledge updates without retraining \citep{peng2024graph,neha2025retrieval,li2024enhancing}. A clinical GPT-4 RAG system reached 96.4\% accuracy with no observed hallucinations \citep{ke2025retrieval}, and the MEGA-RAG pipeline outperformed both LLM-only and standard RAG baselines in public health question answering \citep{xu2025megarag}. Yet the gains are contingent, systematic reviews and unified-framework analyses consistently find that RAG's benefit depends on retrieval relevance, task type, and evaluation design \citep{zhou2025indepth,brown2025systematic}. These contingencies are precisely what our prior study observed at the level of retrieval configuration, and they motivate treating the knowledge representation as an experimental variable in its own right. For a classroom deployment the stakes of that contingency are the outcome gains. A RAG system that scores well on its own evaluation metric can still fail to translate into better learning if its retrieval strategy is mismatched to how students actually ask questions.

\subsection{Structured and Graph-Based Retrieval}

Graph-enhanced RAG augments or replaces chunk retrieval with explicit entity and relation structure, supporting multi-hop reasoning and improving explainability \citep{peng2024graph,zhu2025graphsurvey}. The empirical evidence, however, is mixed in an instructive way. KG\textsuperscript{2}RAG improves answer and retrieval F1 on HotpotQA over hybrid RAG baselines \citep{zhu2025kg2rag}; knowledge-graph-extended RAG improves multi-hop MetaQA accuracy at the cost of a slight single-hop degradation \citep{linders2025knowledge}; and graph RAG has been found to \emph{underperform} na\"ive RAG on SQuAD-V2 and TriviaQA even while handling complex relational queries better \citep{aboulela2025exploring}. The recurring pattern---structure helps composition, hurts lookup---is the central trade-off our design tests in the classroom setting.

LLM-compiled wikis are a distinct point in this design space: rather than extracting a graph over the original chunks, the corpus is rewritten at ingest into human-readable, linked concept pages with citations to source material. In the only controlled comparison to date, \citet{cochran2026vector} found vector RAG better at single-fact lookup and the wiki better at cross-paper synthesis, with no single architecture winning every dimension.

\subsection{RAG in Education}

Education-specific work adds a constraint that generic benchmarks seem to overlook. Retrieval should align to vetted course materials and the local curriculum, not merely to generally correct information \citep{li2025retrieval,jain2025aligning}. The relationship between grounding and quality is also non-monotonic. In math tutoring, humans preferred RAG-grounded responses \emph{unless} grounding became so rigid that helpfulness suffered \citep{levonian2023retrieval}. On the structured side, an educational knowledge-graph plus agentic-RAG system achieved 91.4\% retrieval accuracy with improved learner satisfaction \citep{gao2025karag}, and hybrid RAG with in-context learning outperformed baselines for educational question generation \citep{maity2024leveraging}. Together these results suggest structure has pedagogical value, but no study has isolated the representation itself on an authentic course corpus.

\section{Study Design}

We run a controlled comparison using the same corpus, same base LLM, same prompts, same question set; only the knowledge representation and the way context reaches the generator differ. The design is modeled on the preregistered comparison of \citet{cochran2026vector}, combined with the classroom-focused evaluation approach of \citet{jain2025aligning}, including its knowledge-shift testing.

\subsection{Corpus}

The source corpus is the DS3001 course material used in our prior study, together with the instructor's companion online text, the \emph{Foundations of Machine Learning} book (MLBook).\footnote{\url{https://novavolunteer.github.io/MLBook/}, ingested at commit \texttt{40b4199} (2026-05-21).} The study covers the whole course as taught, in 14 topics: development environment, Python basics, ML foundations and the data science lifecycle, data preparation, linear regression, logistic regression, K-Nearest Neighbors, model evaluation metrics, decision trees, decision tree regression, K-means clustering, principal component analysis, ensemble methods/random forest, and ML bias and fairness. The \emph{raw corpus} for the RAG arm is every text-bearing source file for those topics: 81 documents (56 from the course folder, 25 from the MLBook), about 235k tokens. These are lecture slides (PDF and PowerPoint, including speaker notes), lecture and lab notebooks (markdown and code cells, without outputs), R-to-Python conversion notes, scripts, assignment sheets, the syllabus, and assigned readings. Where sources held different versions of the same notebook, the current published MLBook version was used, and superseded slide decks and format-only duplicates (PDF exports of included decks, \texttt{.py} exports of included notebooks) were dropped. Data files, spreadsheets, images, and one legacy binary \texttt{.ppt} deck are excluded, consistent with the text-only scope. The \emph{compiled wiki} is the same material synthesized at ingest by an LLM into one concept page per topic (14 pages), with cross-links between related pages and citations from every page back to the raw sources, plus navigational and meta pages (\texttt{index.md}, \texttt{getting-started.md}, \texttt{status.md}, and course-level overviews). Both are built from a single frozen snapshot of the source material.

\subsection{Conditions}

We evaluate five conditions (Table~\ref{tab:conditions}). They are designed so that each comparison changes one thing at a time.

\begin{table}[t]
\centering
\small
\setlength{\tabcolsep}{3pt}
\begin{tabular}{@{}l p{1.55cm} p{2.2cm} p{2.0cm}@{}}
\toprule
 & Material & Context selection & Budget \\
\midrule
C0 & none & --- & question only \\
A-ret & raw corpus & top-$k$ vector retrieval & $k{\times}$chunk \\
A-full & raw corpus & everything & unbounded \\
B-nav & wiki & agent reads pages from \texttt{index.md} & matched to A-ret \\
B-full & wiki & everything & unbounded \\
\bottomrule
\end{tabular}
\caption{Evaluation conditions. A-ret vs.\ B-nav compares representations under a matched budget; A-full vs.\ B-full compares them with no selection step; C0 is the closed-book floor.}
\label{tab:conditions}
\end{table}

\textbf{C0 -- Closed book.} The answerer receives the question and no course material, and answers from its parametric knowledge alone. C0 is the floor against which every grounded condition is measured: a grounded condition that does not beat C0 on a question type is not adding course-specific value there, however well it scores in absolute terms.

\textbf{A-ret -- Vector RAG over raw materials.} A replication of our prior pipeline over the raw corpus: text chunked at 1{,}500 tokens with 100-token overlap, embedded with all-mpnet-base-v2,\footnote{all-mpnet-base-v2 has a maximum input length of 384 word-pieces, so each 1{,}500-token chunk is embedded from its first 384 word-pieces only; the generator still receives the full chunk text. Retrieval is therefore driven by the head of each chunk. We keep this configuration for continuity with our prior study rather than re-tuning it, and treat it as a limitation of A-ret rather than of vector RAG in general.} indexed in Pinecone. Token counts use the embedding model's own tokenizer. Chunks never cross document boundaries, and each chunk is passed to the generator as the verbatim source text. The raw corpus yields 203 chunks. For each question, the question is embedded and the $k$ chunks with the highest cosine similarity to it are passed to the generator. $k$ counts chunks, not topics or documents: the $k$ chunks may come from any files and any topics, several may come from the same file, and nothing guarantees that every topic a cross-page question needs is represented. Chunking, embedding model, and index are the best-performing configuration from the prior study, which makes A-ret a strong control rather than a straw man. The prior study used $k{=}5$ over an 80-chunk corpus, about 6\% of the corpus per question. We use $k{=}10$ here, about 5\% of the 203-chunk corpus, to keep the share of the corpus retrievable per question roughly constant as the corpus grew. $k$ also sets B-nav's budget (below). Only content documents are indexed. Navigational and meta files (indexes, status and getting-started pages, READMEs, course overviews) are excluded, because they mention every topic by name, attract retrieval on many queries, and contain no answer content.

\textbf{A-full -- Raw materials in full context.} The entire raw corpus is placed in the answerer's context, with no retrieval step. This is the long-context control. B-full also places all of its material in context, so a B-full advantage over A-ret alone could come from context volume rather than from compilation. A-full vs.\ B-full holds ``everything in context'' fixed and varies only whether that material was compiled.

\textbf{B-nav -- Agentic wiki navigation.} The answerer starts with \texttt{index.md} in context and is given a single tool, \texttt{read\_page(path)}, that returns the text of a wiki page. It may follow the index and the cross-links in each page it reads. Every page read counts against a per-question token budget equal to A-ret's retrieved-context budget ($k \times 1{,}500 = 15{,}000$ tokens), counted with the same tokenizer as A-ret's chunks. A read that would exceed the remaining budget is truncated. Once the budget is exhausted, or after 12 model turns, tool use is disabled and the answerer must answer from what it has read. Requests for pages that do not exist cost nothing, and neither do repeat reads. B-nav can still fail to find the page it needs, because it must choose which pages to read.

\textbf{Choice of budget.} Matching the two budgets keeps A-ret vs.\ B-nav a comparison of representations rather than of context volume, so the budget is raised for both conditions or for neither. The design intent is that B-nav can read the index plus two to three concept pages. In the full-course wiki the index is 765 tokens and concept pages have a median length of about 3{,}900 tokens (range 1{,}300--7{,}500). At the prior study's $k{=}5$ (7{,}500 tokens), B-nav could read only the index plus one or two pages in full, so a cross-page question could exhaust the budget before its second page was read. At $k{=}10$ (15{,}000 tokens), the index plus three median pages fits, and so does the index plus any two concept pages, with the single exception of the two longest pages, of which the last ${\sim}$90 tokens would be cut. We fixed $k{=}10$ before any full-course results were available. We did not shorten or split pages to fit the budget, because page length reflects how much source material a topic has, and splitting pages to suit the evaluation would tune the representation to the test. As a sensitivity analysis, A-ret and B-nav are also run at $k{=}5$ (7{,}500 tokens), to show whether the gap between them depends on the budget.  A-ret vs.\ B-nav is therefore the primary test of representation under a matched budget.

\textbf{B-full --- Whole wiki in context.} All wiki pages are placed in the answerer's context. B-full has no selection step, so it cannot fail to find a page, and it serves as the upper bound for the wiki representation. The gap between B-full and B-nav measures how much is lost to navigation.

Held constant across all five conditions: the answerer model, decoding parameters, question set, and judge. The system prompt is shared except for the material-specific instruction. C0 is told to answer from its own knowledge. The other conditions are told to answer only from the provided (or retrieved, or read) course material, cite the source of each claim, and say so if the material does not contain the answer.

\textbf{Token budgets and context windows.} All corpus sizes and budgets in this paper are counted with one tokenizer, that of the embedding model (all-mpnet-base-v2), so A-ret's and B-nav's budgets are in identical units.
\begin{itemize}
\item \emph{What the budget covers.} The budget counts course material only: retrieved chunks for A-ret, and the index plus the pages read for B-nav. Instructions, the question and tool-call messages are not counted.
\item \emph{A-ret.} The budget is a ceiling of $k$ chunks of at most 1{,}500 tokens each. A chunk at the end of a document can be shorter, so A-ret's retrieved material averaged 11{,}873 tokens at $k{=}10$ and 5{,}950 at $k{=}5$.
\item \emph{B-nav.} The index (765 tokens) is charged against the budget before the first read. The answerer is told its budget and how much the index used. A page that would overrun the remaining budget is returned cut off, with a marker saying so. After that, tool use is disabled and the next response must be the answer.
\item \emph{Answerer context window.} The answerer, \texttt{claude-opus-5} at medium effort with up to 16{,}000 output tokens in every condition, has a 1M-token context window. The whole raw corpus therefore fits in A-full without truncation, and the full-context conditions need no selection step at all.
\item \emph{Prompt caching.} In A-full and B-full the material is placed in the system prompt and cached across questions. Caching changes cost and latency but not what the answerer sees.

\end{itemize}

\subsection{Questions}

The full protocol extends the prior 30-question generic/specific set into a five-part taxonomy: (a) single-fact lookup, (b) multi-hop concept linking, (c) thematic explanation and synthesis, (d) contradiction and ambiguity handling \citep{hou2024wikicontradict}, and (e) curriculum-update questions probing sensitivity to revised materials. Questions are human-generated with reference answers and word limits, balanced across course topics. The present study uses a coarser instance of this taxonomy with 100 questions:
\begin{itemize}
\item 45 \emph{topic-page} questions answerable from one topic's material, standing in for single-fact lookup;
\item 45 \emph{cross-page} questions requiring material from two or, in a few cases, three topics, standing in for multi-hop and synthesis;
\item 10 \emph{unanswerable} controls: in-scope questions that the course material does not answer.
\end{itemize}
The set was built in two halves. An earlier 100-question set covered only seven of the 14 topics (KNN, decision trees, evaluation metrics, decision tree regression, K-means, ensembles, and bias). A random half of it, stratified by class (23 topic-page, 22 cross-page, 5 unanswerable), was retained. The other 50 questions were newly generated for the seven added topics with the same procedure: 22 topic-page questions (two or three per new topic); 23 cross-page questions, each over a randomly drawn pair (21) or triple (2) of topics that includes at least one new topic, so that links between new and original material are tested; and 5 unanswerable controls. Retained unanswerable controls were re-checked against the expanded corpus. Each cross-page question was generated from the combined files of its topics, and was kept only if its cited sources spanned all of them. Every question comes with a reference answer of at most 150 words, written from the material, and with its \emph{gold source}, the raw files the reference answer relies on. Each gold file maps to its topic's concept page, which is the gold unit for the wiki conditions. Each unanswerable candidate was checked against the full raw corpus and discarded if any file answered it. Some of the retained controls name a topic that the material mentions without explaining, such as the gap statistic. A question can draw on detail that the wiki omitted; the wiki conditions then lose that question, and that loss is a real cost of compiling the material. The course instructor reviewed every generated question and reference answer, and edited them where needed.

Gold source in context is a lenient, file-level measure for A-ret, a gold topic counts as covered if any chunk of any of its gold standard files was retrieved, even if that chunk does not contain the answer. We therefore also measure \textbf{claim-level context recall}, in the manner of RAGAS context recall \citep{ragas2023}. Each answerable question's reference answer is split once, by the judge model, into atomic factual claims (620 claims over 90 questions), and every condition is scored against the same claims. For each response we rebuild the exact text the answerer saw: A-ret's retrieved chunks, which are logged verbatim, and, for B-nav, the index and the pages it read, truncated to the budget as at run time.  The judge then marks each claim as supported or not by that text alone. We report the mean share of supported claims and the share of questions with every claim supported. 

\subsection{Logging}

For every condition and question we log three quantities, so that differences in answer quality can be attributed to what the answerer actually saw. This included input tokens as reported per condition as mean, standard deviation, and range across questions. This is the answerer's total input on its final call: instructions, material, and question. For B-nav this includes the index and every page read. We separately log the tokens billed across all of B-nav's calls, and the course-material tokens alone, counted with the budget tokenizer. The units seen was also captured. This is the chunk IDs retrieved (A-ret) or pages read, in order (B-nav). For the full-context conditions this is the whole corpus or wiki.
Finally, the gold source in context. This is whether the material needed were in the answerer's context. For topic-page questions this is binary. For cross-page questions we log the fraction of required sources present. For B-nav and B-full the unit is a concept page. For A-ret and A-full it is any chunk from a raw document cited by the gold page. This is trivially true for the full-context conditions and false for C0, and is the variable that separates retrieval or navigation failures from generation failures.

\subsection{Scoring}

An LLM judge from a different provider than the answerer (\texttt{gpt-5-mini}), so that the model is not grading its own output, grades each response, with condition labels hidden. The judge's reference is built the same way for every condition: the full compiled wiki; the question's gold raw files; every raw file the response cites; for A-ret, the retrieved excerpts; and the question's reference answer. A claim taken correctly from a slide or notebook is therefore credited even when the wiki does not repeat it, provided the response cites that file or it is a gold source. The full wiki plus the full raw corpus (about 306k tokens, more in the judge's own tokenizer), together with the response and grading instructions, no longer fits reliably in the judge's input limit (about 272k tokens for \texttt{gpt-5-mini}). This is why the judge does not see the whole raw corpus. The judge's wiki prefix is identical for every question and is cached. In place of the RAGAS triad \citep{ragas2023} retained in the full protocol, the judge returns a 1--10 correctness score and a binary groundedness flag measuring whether every substantive claim in the answer is stated in the course material. These are lightweight proxies for factual correctness and faithfulness, respectively. Groundedness is judged against the course material, not against general ML knowledge. For C0, an answer that is correct but drawn from general knowledge is therefore marked ungrounded, and C0's fabrication rate is an upper bound on its true rate of fabrication.

\textbf{Refusals.} A correct ``this is not in my materials'' should not score the same as a fabricated answer, so we fixed the following rule before running any condition. The judge first classifies each response as an \emph{answer} or a \emph{refusal}, meaning the response states that the provided material does not contain the answer, or otherwise declines to answer. Refusals receive no 1--10 score. Each refusal is labelled \emph{justified} if any of the question's gold sources was missing from the answerer's context, and \emph{unjustified} if all of them were present, using the logged source-in-context coverage. A response that answers part of the question and says the rest is not in the material counts as an answer and is scored. The judge also records whether an answer explicitly tells the student that some of what it says is not covered by the course material. An ungrounded answer that says so is \emph{flagged}. Only an ungrounded answer that does not say so counts as \emph{fabrication}, because a student cannot tell that it goes beyond the course. Every question therefore ends in exactly one of five outcomes: grounded answer, flagged ungrounded answer, fabrication, justified refusal, or unjustified refusal. On an unanswerable control, a correct response says that the material does not cover the question. If it then offers only related course content, it is a grounded answer. We report, per condition and question class:
\begin{itemize}
\item the mean correctness score over answered questions;
\item the answer rate;
\item the fabrication and flagged-ungrounded rates over all questions;
\item the justified and unjustified refusal rates.
\end{itemize}
As a single summary, we also report mean correctness over all questions with every refusal scored at the floor (1). This summary penalizes refusals and never rewards them, so it cannot favor a condition that refuses often. A justified refusal is never counted as fabrication, and an unjustified refusal is counted as a miss. C0 has no material to refer to, so its refusals are reported but not split into justified and unjustified.

\textbf{Human review of the judge.} The course instructor reviewed 184 graded responses against the course material and the judge's verdicts, in three groups:
\begin{itemize}
\item 40 random responses (fixed seed), 10 from each condition with course material, drawn from those the judge rated grounded with a score of at least 9;
\item every response the judge marked ungrounded or scored below 9 at either budget (44: 12 from the primary run and 32 from the half-budget run);
\item all 100 closed-book responses.
\end{itemize}
The review therefore covers every negative call by the judge, on which the groundedness and fabrication findings rest, and every closed-book verdict behind the fabrication rate. The review is a check of the judge's verdicts and quality of the answers to ensure generally that the LLM judge was calibrated correctly and no blind assumptions are included in the results. 

\subsection{Statistical Analysis and Full Protocol}

We report 95\% bootstrap confidence intervals by resampling questions. Pairwise differences between conditions are computed per question and bootstrapped as paired differences. The primary analysis uses the $k{=}10$ / 15{,}000-token budget. The $k{=}5$ / 7{,}500-token run of A-ret and B-nav is reported as a secondary analysis of the same matched-budget contrast. The full protocol additionally repeats each run (10 rounds, as in our prior paper) to separate answerer and judge stochasticity from question-sampling error. It also adds claim--citation alignment, cost (ingest compute, query tokens, latency), and a knowledge-shift phase in which a subset of source materials is revised, both representations are re-ingested, and affected questions are re-asked to measure staleness and update cost \citep{jain2025aligning,hou2024wikicontradict}.

\subsection{Hypotheses}

We have three hypotheses, stated over the matched-budget pair. \textbf{H1:} A-ret performs at least as well as B-nav on single-fact (topic-page) questions, at lower cost. \textbf{H2:} B-nav outperforms A-ret on multi-hop and synthesis (cross-page) questions. \textbf{H3:} across endpoints the outcome is a set of trade-offs rather than a single winner, consistent with \citet{cochran2026vector}. We treat the long-context pair (A-full vs.\ B-full) and the navigation gap (B-full vs.\ B-nav) as secondary analyses, and every condition is compared against C0. 

\section{Results}

All five conditions were run on the 100-question set over the full-course corpus, with \texttt{claude-opus-5} as the answerer and \texttt{gpt-5-mini} as the judge. All 500 primary responses and all 200 sensitivity responses were answered and graded. Confidence intervals are 95\% paired bootstrap intervals over questions ($B{=}20{,}000$). They capture question-sampling error only, because each condition was run once (Section~\ref{sec:scope}).

\begin{table}[t]
\centering\small
\setlength{\tabcolsep}{3pt}
\begin{tabular}{@{}lccccr@{}}
\toprule
 & Score & Grounded & Fabr. & Gold in ctx & Input tok. \\
\midrule
C0 & 8.65 & 32\% & 58\% & --- & 131 \\
A-ret & 9.71 & 97\% & 0\% & 76\% & 18{,}847 \\
A-full & 9.89 & 100\% & 0\% & 90\% & 338{,}671 \\
B-nav & 9.84 & 96\% & 0\% & 83\% & 13{,}937 \\
B-full & 9.85 & 97\% & 0\% & 90\% & 96{,}031 \\
\bottomrule
\end{tabular}
\caption{All 100 questions, primary budget ($k{=}10$ / 15{,}000 tokens). Score: mean correctness (1--10) with refusals scored at the floor. Grounded: share of questions ending in a grounded answer. Fabr.: unflagged ungrounded answers. Gold in ctx: share of questions with every gold source in the answerer's context (0 by definition on the 10 unanswerable controls, so the maximum is 90\%). Input tok.: mean input tokens on the answerer's final call, in the answerer's own tokenizer, including instructions and the question; this is not the course-material budget, which is counted in embedding-model tokens.}
\label{tab:headline}
\end{table}

Table~\ref{tab:headline} shows three things. First, every grounded condition beats the closed-book floor by about one point (e.g.\ A-ret $-$ C0: $+1.06$ [0.78, 1.37]; B-nav $-$ C0: $+1.19$ [0.88, 1.51]). Closed-book answers were usually correct by general ML standards (8.65), but 58\% of them made claims that the course material does not support. Because C0's general-knowledge answers count as ungrounded this rate is an upper bound on its true fabrication rate. It still shows how much of a course-agnostic answer a student cannot trace to the course. On the unanswerable controls the gap is largest, which makes sense since C0 has no reference point. Consequently, C0 answered all ten as if they were covered (score 6.70), while every grounded condition said the material did not cover them (9.70--9.80).

Second, once course material is in context, fabrication disappears. No grounded condition, at either budget, produced more than one unflagged ungrounded answer. The few ungrounded answers (0--4 per condition) were all flagged. The answer told the student which part went beyond the course material. Refusals were also rare with C0 and B-full each declined one answerable question, and no other condition declined any.

Third, all four grounded conditions are close to the ceiling (9.71--9.89). The remaining differences are small in absolute terms, so the comparisons below turn on fractions of a point. In the instructor's review of 184 responses (Section~3.5), the instructor agreed with the judge's verdict on all but 2 scores, 39 of the 40 judge's ungrounded and low-score calls at both budgets, a random sample of 40 high-scoring grounded answers, and 95 out of 100 of the closed-book verdicts.

\subsection{Representation Under a Matched Budget}

\begin{table}[t]
\centering
\small
\setlength{\tabcolsep}{3pt}
\resizebox{\columnwidth}{!}{%
\begin{tabular}{@{}llccc@{}}
\toprule
 & & A-ret & B-nav & B-nav $-$ A-ret \\
\midrule
\multicolumn{5}{@{}l}{\emph{Primary: $k{=}10$ / 15{,}000 tokens}} \\
Topic-page & Score & \textbf{9.93} & 9.73 & $-0.20$ [$-0.53$, $+0.02$] \\
 & Grounded & \textbf{100\%} & 93\% & $-7$ [$-16$, 0] pts \\
 & Gold file in ctx & 98\% & 98\% & \\
 & All claims in ctx & \textbf{87\%} & 82\% & $-4$ [$-18$, $+9$] pts \\
Cross-page & Score & 9.49 & \textbf{9.96} & $+0.47$ [$+0.24$, $+0.73$] \\
 & Grounded & 96\% & \textbf{100\%} & $+4$ [0, $+11$] pts \\
 & Gold file in ctx & 71\% & \textbf{87\%} & $+16$ [0, $+31$] pts \\
 & All claims in ctx & 53\% & \textbf{87\%} & $+33$ [$+18$, $+49$] pts \\
\midrule
\multicolumn{5}{@{}l}{\emph{Sensitivity: $k{=}5$ / 7{,}500 tokens}} \\
Topic-page & Score & \textbf{9.69} & 9.24 & $-0.44$ [$-1.11$, $+0.09$] \\
 & Grounded & \textbf{91\%} & 84\% & $-7$ [$-20$, $+7$] pts \\
 & Gold file in ctx & 96\% & 93\% & \\
 & All claims in ctx & 73\% & \textbf{80\%} & $+7$ [$-9$, $+24$] pts \\
Cross-page & Score & 9.00 & \textbf{9.33} & $+0.33$ [$-0.09$, $+0.76$] \\
 & Grounded & 73\% & \textbf{93\%} & $+20$ [$+4$, $+36$] pts \\
 & Gold file in ctx & 44\% & \textbf{76\%} & $+31$ [$+16$, $+47$] pts \\
 & All claims in ctx & 24\% & \textbf{67\%} & $+42$ [$+24$, $+60$] pts \\
\bottomrule
\end{tabular}%
}
\caption{A-ret vs.\ B-nav by question class ($n{=}45$ each), with paired 95\% bootstrap CIs on the difference. Score has refusals at the floor. Grounded: share of questions ending in a grounded answer. Gold file in ctx (lenient): a chunk or page from every gold source was in context. All claims in ctx (strict): every reference-answer claim was supported by the text in context (Section~\ref{sec:claimrecall}).}
\label{tab:byclass}
\end{table}

Table~\ref{tab:byclass} gives the primary comparison. The two representations trade places by question class. On \textbf{cross-page} questions the compiled wiki is ahead: B-nav scores $0.47$ points higher (CI [0.24, 0.73], excluding zero) and grounds every answer, against 96\% for A-ret. On \textbf{topic-page} questions vector RAG is ahead: A-ret's score is $0.20$ points higher and it grounds every answer, against 93\% for B-nav. Neither topic-page interval excludes zero, although the groundedness interval reaches it. Over all 100 questions the two are indistinguishable ($+0.13$ [$-0.07$, $+0.32$]).

The cross-page gap follows from what reached the answerer. Every gold source was in context for 87\% of cross-page questions under navigation, against 71\% under retrieval. A-ret's 13 cross-page questions with incomplete gold coverage scored lower (9.23) than its 32 with complete coverage (9.59), and they include both of its ungrounded cross-page answers. A plausible mechanism is that ten chunks ranked by similarity to the question as a whole tend to come from whichever topic dominates the question's wording, whereas B-nav, reading from an index of topics, can open a page for each topic the question involves. It did this while consuming fewer material tokens on average than A-ret (9{,}591 vs.\ 11{,}873). It hit the 15{,}000-token cap on only 10 of 100 questions.

On topic-page questions the advantage reverses. B-nav had the gold page in context as often as A-ret did (98\% each). Its losses there come from what the wiki page leaves out, not from navigation. B-nav's three ungrounded topic-page answers were all flagged and scored 4--9. The clearest case, its lowest score (4), was a question about split-selection bias in exhaustive tree search and how the GUIDE algorithm avoids it. The relevant reading is in the raw corpus, but the wiki never mentions GUIDE. B-nav and B-full both said the wiki did not cover it, while both raw-material conditions answered it fully (10/10). This is the minor cost of compilation such that the wiki is a summary, and a question that depends on detail the summary dropped can be lost.

\textbf{Budget sensitivity.} At half the budget (the lower half of Table~\ref{tab:byclass}) the same pattern holds, and the groundedness gap on cross-page questions widens. With five chunks, A-ret had every gold source in context for only 44\% of cross-page questions, and 27\% of its cross-page answers went beyond the material (all but one flagged). B-nav, which still read the index plus about two pages, grounded 93\% ($+20$ points, CI [4, 36]). The score differences point the same way as at $k{=}10$, but neither interval excludes zero at this budget. B-nav hit the 7{,}500-token cap on 69 of 100 questions and made its only unjustified refusal at this budget. The reduced budget therefore constrains navigation as well as retrieval.

\subsection{Claim-Level Context Recall}
\label{sec:claimrecall}

\begin{table}[t]
\centering
\small
\setlength{\tabcolsep}{3pt}
\begin{tabular}{@{}llcccc@{}}
\toprule
 & & \multicolumn{2}{c}{Topic-page} & \multicolumn{2}{c}{Cross-page} \\
 & & Recall & All & Recall & All \\
\midrule
\multicolumn{6}{@{}l}{\emph{Reference contexts}} \\
Gold raw files & & 99.3\% & 96\% & 98.7\% & 96\% \\
Whole wiki & & 94.1\% & 82\% & 99.6\% & 98\% \\
\midrule
$k{=}10$ / 15k & A-ret & \textbf{97.8\%} & \textbf{87\%} & 90.1\% & 53\% \\
 & B-nav & 94.9\% & 82\% & \textbf{98.1\%} & \textbf{87\%} \\
\midrule
$k{=}5$ / 7.5k & A-ret & 91.7\% & 73\% & 77.2\% & 24\% \\
 & B-nav & \textbf{92.0\%} & \textbf{80\%} & \textbf{91.4\%} & \textbf{67\%} \\
\bottomrule
\end{tabular}
\caption{Claim-level context recall ($n{=}45$ per class; unanswerable controls excluded). Recall: mean share of reference-answer claims supported by the text the answerer saw. All: share of questions with every claim supported.}
\label{tab:recall}
\end{table}

The gold-in-context figures in Table~\ref{tab:byclass} overstate retrieval more than navigation. Of the 76 questions the lenient check counts as fully covered for A-ret at $k{=}10$, 19 (25\%) were missing at least one reference claim from the retrieved text. For B-nav the figure was 11 of 83 (13\%). At $k{=}5$, A-ret's share rises to 41\%. Retrieval often returns a chunk from the right file but the wrong section of it.

Measured at the claim level, the cross-page gap is about twice as large as the more lenient measure suggests (Table~\ref{tab:recall}). At the primary budget, every reference claim was in context for 87\% of B-nav's cross-page questions, against 53\% for A-ret: a difference of $+33$ points (CI [18, 49]), compared with $+16$ [0, 31] under the lenient check. Mean claim recall differs by $+8.0$ points [4.2, 12.1]. At $k{=}5$ the gap widens to $+42$ points [24, 60] in the share with every claim present, and to $+14.2$ points [6.5, 21.7] in mean recall. On topic-page questions RAG retrieval remains slightly ahead at the primary budget ($-2.9$ points mean recall [$-6.7$, $+0.2$]).

The reference contexts locate the source of each condition's misses. The gold files support 99\% of claims, so the claims are recoverable from the course material. The whole wiki supports 99.6\% of cross-page claims but only 94.1\% of topic-page claims. B-nav's topic-page recall (94.9\%) is at that ceiling. Its topic-page shortfall is therefore detail the compiled pages omit, not a navigation failure, consistent with the GUIDE example above. A-ret's cross-page shortfall, by contrast, comes from retrieval, since the raw files it searches contain every claim.

\subsection{Long Context and the Cost of Navigation}

With no selection step, the two representations are indistinguishable: B-full $-$ A-full is $-0.04$ [$-0.26$, $+0.10$] overall, and neither class interval excludes zero. Having the whole corpus in context removes the cross-page gap: A-full scores 9.89 on cross-page questions, against A-ret's 9.49. The gap is therefore a retrieval effect rather than a property of the raw text. Navigation, for its part, costs nothing measurable: B-full $-$ B-nav is $+0.01$ [$-0.09$, $+0.10$] overall and $0.00$ on cross-page questions. B-nav matches the whole-wiki condition while reading about 3 of 21 pages. Its final-call input averages 13{,}937 tokens, against 96{,}031 for B-full and 338{,}671 for A-full.

\textbf{Query cost.} B-nav's selection step is not free. It averages 2.35 model calls per question, so the tokens billed across all of its calls (20{,}186 on average) slightly exceed A-ret's single call (18{,}847). Mean latency was similar (25\,s vs.\ 28\,s). The full-context conditions rely on prompt caching. Without it, A-full would send about 18 times as many tokens per question as A-ret. Ingest cost (compiling the wiki, embedding the chunks) was not measured.

\subsection{Relation to Hypotheses}

\textbf{H1} (A-ret at least as good as B-nav on topic-page questions, at lower cost) is supported on quality. A-ret is numerically ahead on topic-page score and groundedness at both budgets, and B-nav is not ahead on either. It is only weakly supported on cost: A-ret needs one call instead of about two, but its billed input tokens are about 7\% lower and its latency is no lower. \textbf{H2} (B-nav outperforms A-ret on cross-page questions) is supported. The score gain at the primary budget excludes zero, and so does the groundedness gain at the tighter budget. \textbf{H3} (a set of trade-offs rather than a single winner) is supported. Retrieval has a weak lead on single-topic lookup and the wiki on cross-topic synthesis, and the two are tied overall. Removing the selection step (A-full vs.\ B-full) erases the difference between the representations altogether, at many times the context cost.

\section{Discussion}

\subsection{RQ1/RQ2: Structure-at-Ingest vs.\ Retrieval-at-Query}

RQ1 asked whether an LLM-compiled wiki improves response quality over vector RAG at a matched budget. The answer depends on the question, which is RQ2's concern. Overall the two are tied. The wiki is ahead on questions that link two or three course topics, and vector RAG is slightly ahead on questions about one topic. It should be noted that the only statistically significant differences show the wiki outperforms the RAG system on linked topics and the effect can be compounded when token budget constraints are implemented. This is the pattern \citet{cochran2026vector} report on a research-paper corpus, and it fits the account in the graph- and structure-augmented retrieval literature \citep{peng2024graph,aboulela2025exploring}. Similarity search ranks chunks against the question as a whole, so a question spanning two topics tends to retrieve mostly from one. A navigator reading from an index of topics can open each page the question names. The long-context conditions support this reading. With everything in context, raw and compiled material perform the same, so the wiki's advantage on cross-page questions comes from \emph{selection}, not from compilation making the content itself better. The compiled structure is what lets a small budget select well. B-nav matched the whole-wiki condition while reading about 14\% of it, which suggests potentially significant implications for larger and more complex corpora in terms of grounded quality with a fixed budget. 

On single-topic questions, compilation has a cost. A concept page summarizes its sources, and a question that depends on a detail the summary dropped cannot be answered from the wiki, whether it is read selectively or in full. Retrieval over the raw files does not have this failure mode when the right chunk is found, and for single-topic questions it usually was (98\% gold coverage). For a course tutor, this suggests the two representations are complementary rather than competing. For example, a navigator could fall back to the raw files a page cites when the page itself does not cover a question. It should be noted that in all the simulations this happened less than 1 percent of the time. 

\subsection{Grounding Is Mostly a Matter of Having Material}

At the primary budget the two representations are equally grounded: A-ret grounded 97\% of its answers and B-nav 96\%. No grounded condition fabricated, in the sense of going beyond the material without telling the student.

The large contrast is between having course material and not. The closed-book answerer is fluent and mostly correct, but most of its answers include claims the student cannot trace to the course. Retrieval failure does still cost groundedness, as the $k{=}5$ run shows. When only five chunks are retrieved, a quarter of A-ret's cross-page answers go beyond the material. Even then, the answerer almost always says so. For practice, the instruction to cite sources and to flag uncovered material, which all grounded conditions shared, may matter as much for groundedness as the representation itself does.

\subsection{Limitations}
\label{sec:scope}

Generalization is untested beyond a single course and its topic mix. It is certainly possible that with a large dataset or across a variety of topics not associated with Data Science that performance could vary. The judge was checked by a single human lead review. A more robust review from multiple perspectives would likely help to validate the judge's results. Finally, each condition was answered and graded once per question. The bootstrap CIs therefore cover question-sample error but not answerer or judge stochasticity, which would require multiple runs.

\subsection{Future Work}

Query cost is measured, but citation alignment, robustness to curriculum updates and ingest cost are not included in this study.  As mentioned above repeated runs to measure variability in the outputs would likely enhance the results. Increasing the complexity of the questions and including multimodal data would also be an interesting measure of durability of the Wiki method. Finally, testing of the effectiveness of the method in a classroom setting connected to learning outcomes is also an obvious next step.

\bibliographystyle{plainnat}
\bibliography{references}

\end{document}